\documentclass{article}

\PassOptionsToPackage{numbers, compress}{natbib}
\usepackage[dblblindworkshop,final]{neurips_2026}
\workshoptitle{Sim2Science: ML with Imperfect Scientific Models}

\usepackage[utf8]{inputenc}
\usepackage[T1]{fontenc}
\usepackage{hyperref}
\usepackage{url}
\usepackage{booktabs}
\usepackage{amsmath}
\usepackage{amsfonts}
\usepackage{nicefrac}
\usepackage{microtype}
\usepackage{xcolor}
\usepackage{graphicx}

\graphicspath{{figures/}{./}}

\newcommand{\dg}{$^\circ$}
\newcommand{\Rauc}{R_{\mathrm{AUC}}}
\newcommand{\Rspec}{R_{\mathrm{spec}}}

\title{Evaluating Mars 2.0 Across Past and Present Climates:\\
       Interpolation, Extrapolation, and Reanalysis}

\author{%
  \textbf{Kartik Karpenko}$^{1}$ \quad
  \textbf{Karthik Kashinath}$^{2}$ \quad
  \textbf{Thorsten Kurth}$^{2}$ \quad
  \textbf{James W. Head III}$^{3}$ \\[0.5em]
  $^{1}$Los Altos High School, Los Altos, CA, USA \\
  $^{2}$NVIDIA Corporation, Santa Clara, CA, USA \\
  $^{3}$Brown University, Providence, RI, USA
}

\begin{document}
\maketitle

\begin{abstract}
Deep-learning emulators of planetary atmospheres are usually evaluated under conditions similar to those used for training, but their generalization to different climate regimes is largely untested. Early Mars provides a useful test case, as its obliquity varied by tens of degrees and produced distinct climate regimes that can be reproduced with a global climate model. We evaluate Mars 2.0, a HEALPix U-Net surrogate of the Generic Planetary Climate Model in an early-Mars configuration, under four test cases: in-domain, interpolation to a withheld obliquity, extrapolation beyond the training range, and transfer to present-day Mars by fine-tuning on the OpenMARS reanalysis. In-domain, autoregressive rollout error is comparable to the GCM’s own internal-variability level, while the model also generalizes well when interpolating and extrapolating across different obliquity-driven climate regimes, with surface-temperature seasonal damping emerging as the primary out-of-distribution error. Fine-tuning on reanalysis equivalent to 8\% of the pretraining data produces stable rollouts for nearly six held-out Mars years and reproduces the annual surface-temperature cycle to 1\% in amplitude and 0.4\dg{} in phase.
\end{abstract}

\section{Introduction}

Mars preserves thousands of dried-up valley networks and lakes, serving as perhaps the most robust evidence for a profoundly different climate in the Late Noachian--Early
Hesperian, roughly 3.7\,Ga \citep{kite2019geologic,wordsworth2016climate}.
Whether that climate was predominantly ``warm and wet'' or ``cold and icy''
remains open \citep{nature2018marswar}, in part because the two endmember scenarios
produce quasi-identical valley networks \citep{karpenko2026origin}.
Discriminating between them requires exploring a large parameter space of
atmospheric pressures, greenhouse gas compositions, and orbital parameters, the most
influential of which is obliquity. Obliquity varies on a $10^5$-Earth year Milankovitch
timescale with amplitudes of 10--20\dg{} \citep{laskar2004long} and strongly
influences the seasonal cycle and the distribution of surface ice
\citep{mischna2003orbital,forget2006formation}. Three-dimensional global climate models (GCMs) of
early Mars can model these effects \citep{forget2013modelling,
wordsworth2013global} but are too computationally intensive to use for broad parameter sweeps.

Deep-learning emulators offer a promising alternative. Autoregressive models trained on Earth reanalysis now rival numerical weather prediction at medium range \citep{pathak2022fourcastnet,bi2023pangu,lam2023graphcast,lang2024aifs}, while recent models demonstrate stable, accurate climate-length rollouts at orders-of-magnitude lower computational cost \citep{watt2023ace,watt2025ace2,kochkov2024neural,cresswellclay2025deep}.  Particularly promising is the computationally efficient HEALPix U-Net of \citet{karlbauer2024advancing}, which builds on the cubed-sphere architecture of \citet{weyn2020improving} using the equal-area HEALPix mesh \citep{gorski2005healpix}, and demonstrates stable, physically realistic year-long rollouts. This architecture has also recently been applied to present-day Mars \citep{singh2026aircast}.

It is difficult to assess emulator quality in different climate regimes. On Earth,
such tests are difficult because substantially different climates lie primarily in
the future or the poorly observed past~\citep{watsonparris2022climatebench}.
Early Mars lets us instead run the same GCM across different obliquities (axial tilts of the planet) and test
interpolation and extrapolation under changing orbital forcing. Although our focus is on early Mars, we additionally validate the emulator against observation-constrained reanalysis of present-day Mars, which represents a substantially different climate regime. We call our emulator \emph{Mars 2.0}, in homage to NVIDIA's Earth-2 \citep{nvidiaearth2}. Our contributions are:

\begin{itemize}
\item A consistent evaluation protocol applied to four
  test cases: in-domain, interpolation, extrapolation, and reanalysis transfer
  (Section~\ref{sec:protocol}).
\item Interpolation and extrapolation results across five early-Mars
  obliquities, and the identification of surface-temperature seasonal damping as the primary out-of-distribution error (Section~\ref{sec:obliquity}).
\item A transfer study to present-day Mars showing that stable, accurate
  multi-year rollouts require only small amounts of fine-tuning data
(Section~\ref{sec:reanalysis}).
\end{itemize}

\section{Mars 2.0}
\label{sec:model}

\paragraph{Simulator and data.}
We generate training data with the Generic Planetary Climate Model in an early-Mars
configuration \citep{forget2013modelling,wordsworth2013global,
wordsworth2015comparison,turbet2021global}. We use a 1\,bar CO$_2$ atmosphere, a faint young Sun with luminosity 75\% of the present-day value, and a $32\times32$ longitude--latitude grid with 15 hybrid
levels. We simulated five obliquities,
$\{25, 29.25, 33.5, 37.75, 42\}$\dg{}, for 22 Mars years each, while holding other orbital parameters, surface properties, and all physics options
fixed. We chose these values to span the range of obliquities relevant to early Mars. Each obliquity is simulated for 22 Mars years: five spin-up years, ten training years, one validation year, and six test years. The emulator uses the training and validation periods only at 25\dg{} and 33.5\dg{}; the other three obliquities are withheld for testing.
At each obliquity a \emph{twin} simulation branches from the end of year 15
with a perturbed atmospheric state. After a one-year decorrelation period, its remaining six years give us the reference realization defined in Section~\ref{sec:protocol}. All spatial fields are written every
quarter sol. 

\paragraph{State and forcing.}
Mars 2.0 has ten prognostic channels: zonal wind $u$, meridional wind $v$,
temperature $T$, each at three sigma levels ($\sigma \approx 1.00$, $0.94$, and
$0.31$, i.e.\ near-surface, lower and middle atmosphere), and surface
temperature $T_{\mathrm{surf}}$. We also provide two forcing variables: incoming solar radiation, which is time-varying, and topography, which is static. The effect of obliquity is implicitly encoded in the incoming solar radiation field.

\paragraph{Architecture.}
Mars 2.0 uses the DLWP-HEALPix architecture of
\citet{karlbauer2024advancing}, implemented using the corresponding
NVIDIA PhysicsNeMo codebase \citep{physicsnemo}. The model consists of a U-Net \citep{ronneberger2015unet} on a HEALPix mesh at
$N_{\mathrm{side}}=16$ (3072 equal-area pixels), with face-aware padding, an inverted channel layout (256, 128, 64) with dilations (1, 2, 4), ConvNeXt-style residual blocks \citep{liu2022convnet}, and capped GELU activations~\citep{hendrycks2016gaussian}. The model predicts normalized residuals rather than full fields and contains 33.7 M parameters.

\paragraph{Training.}
 Mars 2.0 uses six-Martian-hour steps. We use mean-squared error loss, with atmospheric levels weighted by mass and equal weighting across rollout steps. We train for 150 epochs with the AdamW optimizer, bf16 precision, and a batch size of 8. We employ a multistep curriculum: two future steps for the first 55 epochs, a ramp of one additional step for every two epochs up to twelve future steps, which is then used for the remainder of training. This follows the curriculum of Earth emulators \citep{lam2023graphcast,lang2024aifs}. We also use a learning rate (LR) warm-up from $10^{-7}$ to $10^{-3}$ for five epochs and drop the LR to $2\times10^{-4}$, $4\times10^{-5}$, and $8\times10^{-6}$ at epochs 55, 116, and 136, respectively. Afterwards, we average the weights of five checkpoints from epochs 72--84, and then fine-tune the averaged model for ten additional epochs with Gaussian noise added to the prognostic inputs at $20\times$ each channel's one-step RMSE. This improves stability by exposing the model to perturbations similar to those encountered during the rollout. We repeat this training procedure for three random seeds. For the reanalysis transfer, we fine-tune one of the three pretrained models on OpenMARS \citep{holmes2020openmars} with fixed twelve future steps, and use the same post-ramp learning-rate schedule.

\section{Evaluation protocol}
\label{sec:protocol}

We evaluate in four test cases: in-domain on held-out GCM years at the obliquities used for training $\{25, 33.5\}$\dg{}, interpolation at 29.25\dg{}, extrapolation
at 37.75\dg{} and 42\dg{}, and present-day transfer on held-out years from the OpenMARS reanalysis. For every test case we
use 12 initial conditions uniformly spread across the first
test year, run them autoregressively, and compare to ground truth.

\paragraph{Reference level.}
Two GCM simulations initialized from slightly different atmospheric states will diverge in their day-to-day weather but will retain the same climate. We use this internal variability to set the baseline level of error we can reasonably
ask of the emulator. For metrics that we normalize by internal variability, let \(q\) index obliquity, with $G_q$ the GCM test run, $G'_q$ its twin, and $M_q$ the Mars 2.0 rollout, we define
\begin{equation}\label{eq:rm}
R_m(q) = \frac{m(M_q,G_q)}{m(G_q,G'_q)},
\end{equation}
so that $R{\approx}1$ means the emulator differs from the GCM by about as much as the perturbed GCM realization does. A similar comparison against internal variability is used for Earth climate emulators \citep{watt2025ace2}. We compute the denominator separately at each obliquity to account for possible differences in internal variability.
We do not have a corresponding twin simulation for present-day Mars, so $R$ is not defined for the transfer case. Thus, we report the transfer metrics without normalization.

\paragraph{Metrics.}
We evaluate error growth with lead time \citep{bi2023pangu,lam2023graphcast}, the seasonal cycle and temporal power spectrum \citep{watt2025ace2,cresswellclay2025deep}, and long-term rollout stability \citep{watt2023ace,cresswellclay2025deep}.
Error growth is the area under the curve (AUC)
of standardized RMSE against lead time, summed over the ten prognostic channels and integrated to a lead time of five Mars years. The seasonal cycle is measured by the amplitude and phase errors of the annual harmonic of global-mean \(T_{\mathrm{surf}}\). The power spectrum is evaluated using the spectral distance, which we define as the mean absolute \(\log_{10}\) power ratio between the emulator and truth spectra over 0.3--6 cycles per Mars year. Spectral distance is computed separately for each prognostic channel and averaged across the ten channels before normalization. Stability is the fraction of rollouts that run to the end of the record. We terminate a rollout when any channel's RMSE exceeds $5{\sigma}$, with $\sigma$ computed per-channel from the training data, for three consecutive steps or if its state becomes non-finite. We normalize AUC and spectral distance by their values for the corresponding reference simulation (the twin) as in Eq.~\eqref{eq:rm}, and denote the resulting quantities $\Rauc$ and $\Rspec$. The \(T_{\mathrm{surf}}\) amplitude and phase errors are reported directly as signed percent amplitude error and degrees of solar longitude. For the early-Mars test cases, we compute all accuracy metrics over five Mars years on stable rollouts and report stability separately. For present-day transfer, accuracy metrics are computed only where OpenMARS ground truth data is available.

\paragraph{Evaluation across observation gaps.}
The OpenMARS test years MY27--32 contain two gaps: 720 sols between the
end of the Thermal Emission Spectrometer record and the start of the Mars Climate Sounder record, and 180 sols at a
solar conjunction. Rather than restricting evaluation to shorter segments, we continue each rollout
through both gaps. The model receives synthesized
incoming solar radiation as forcing, and we do not compute metrics during the gaps. When the observational record resumes, we check that the rollout lies within $5{\sigma}$ of ground truth, or force termination.
%A rollout that has drifted away from the truth during the gap would be caught here. All reported accuracy metrics are computed from the parts of the record where the ground truth exists.

\section{Results}
\label{sec:results}

\begin{figure}[t]
  \centering
  \includegraphics[width=\linewidth]{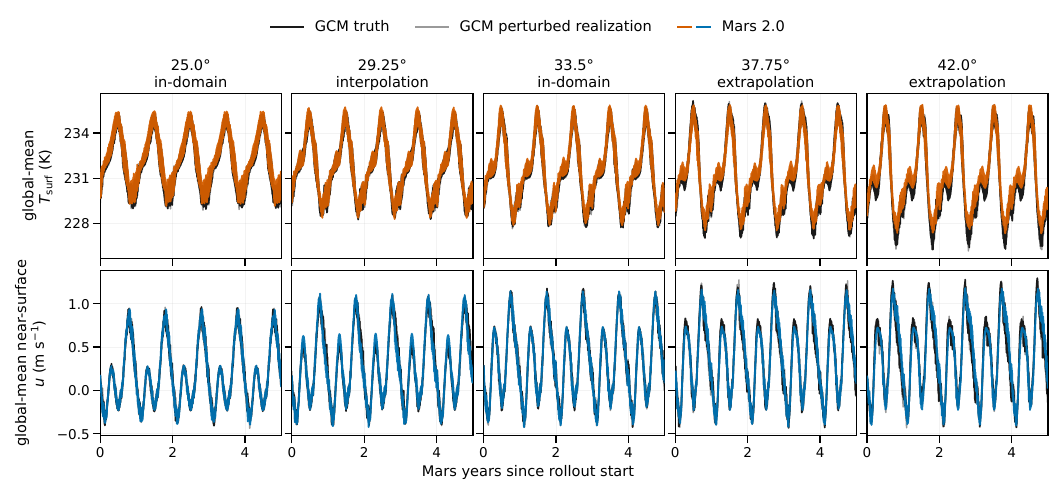}
  \caption{Global-mean surface temperature (top) and near-surface zonal wind
  (bottom) over the five evaluated Mars years at all five obliquities:
  GCM truth (black), the perturbed GCM realization (gray), and the Mars 2.0
  rollout (orange for $T_{\mathrm{surf}}$, blue for $u$). The damped \(T_{\mathrm{surf}}\) seasonal amplitude at 37.75\dg{} and 42\dg{} is visible in the top row.}
  \label{fig:traj}
\end{figure}

\subsection{Obliquity: in-domain, interpolation, extrapolation}
\label{sec:obliquity}

Table~\ref{tab:obliquity} summarizes model performance across the early-Mars test cases and
Figure~\ref{fig:traj} shows representative global-mean trajectories at all five obliquities. In-domain, Mars 2.0 error is comparable to the GCM's own internal-variability
level. $\Rauc$ is 0.99--1.03 at 25\dg{} and 1.06--1.10 at 33.5\dg{}, and $\Rspec$ is 1.10--1.35. Under interpolation (29.25\dg{}) $\Rauc$ rises to 1.22--1.27, but $\Rspec$ remains within the in-domain range and the \(T_{\mathrm{surf}}\) amplitude error, \(+2\) to \(+5\%\), stays within a few percent of the \(+1\) to \(+3\%\) seen in-domain. Beyond the training range, the metrics degrade differently.
$\Rauc$ reaches only 1.27--1.31 at 42\dg{}, while the annual \(T_{\mathrm{surf}}\) amplitude is damped by 6--9\% at 37.75\dg{} and 42\dg{}. That damping is the clearest sign of extrapolation error. It has the same sign across every seed and stable rollout, and is roughly an order of magnitude larger than the 0.7\% twin reference. $\Rspec$ also worsens with extrapolation, going from 1.10--1.35 in-domain to 1.58--1.82 at 42\dg{}. The \(T_{\mathrm{surf}}\) phase error stays within 3\dg{} of solar longitude at all five obliquities. Stability is high in every test case, with 174 of 180 rollouts across five obliquities and three seeds remaining stable to the end of the six-year test record.

\begin{table}[t]
  \centering
  \caption{Results at each obliquity, from 12 rollout starts per seed for three seeds. Cells give the range of the per-seed medians over five Mars years, computed only on the stable rollouts. The stable column counts the rollouts that reach the end of the truth record.}
  \label{tab:obliquity}
  \small
  \begin{tabular}{llcccc}
    \toprule
    obliquity & test case & stable & $\Rauc$ & $\Rspec$ & \(T_{\mathrm{surf}}\) amplitude error (\%) \\
    \midrule
    25\dg{}    & in-domain     & 36/36 & 0.99--1.03 & 1.10--1.28 & $+1$ to $+3$ \\
    33.5\dg{}  & in-domain     & 35/36 & 1.06--1.10 & 1.25--1.35 & $+1$ to $+3$ \\
    29.25\dg{} & interpolation & 35/36 & 1.22--1.27 & 1.14--1.29 & $+2$ to $+5$ \\
    37.75\dg{} & extrapolation & 36/36 & 1.24--1.27 & 1.45--1.54 & $-8$ to $-6$ \\
    42\dg{}    & extrapolation & 32/36 & 1.27--1.31 & 1.58--1.82 & $-9$ to $-7$ \\
    \bottomrule
  \end{tabular}
\end{table}

\subsection{Transfer to present-day Mars}
\label{sec:reanalysis}

Present-day Mars differs from early Mars (the training climate) in surface pressure
(about 6\,mbar vs. 1\,bar), in orbital eccentricity (0.093 vs. the
circular early-Mars configuration), and in its dust-driven thermal
structure. We regrid OpenMARS onto the training format, matching vertical
levels by $\sigma=p/p_s$, compute the incoming solar radiation from
Mars's orbital elements, and recompute normalization statistics on the present-day data subsets used for training. We then fine-tune on MY24--25 (1.68 Mars
years, 4505 quarter-sol samples, 8\% of the early-Mars pretraining data), and on five smaller subsets of it, each half the size of the previous one, down to 141 samples (0.05 Mars years, 0.26\%).
We train one model per subset, use MY26 for validation and MY27--32 for testing,
and also evaluate the pretrained model without fine-tuning.

\begin{figure}[t]
  \centering
  \includegraphics[width=\linewidth]{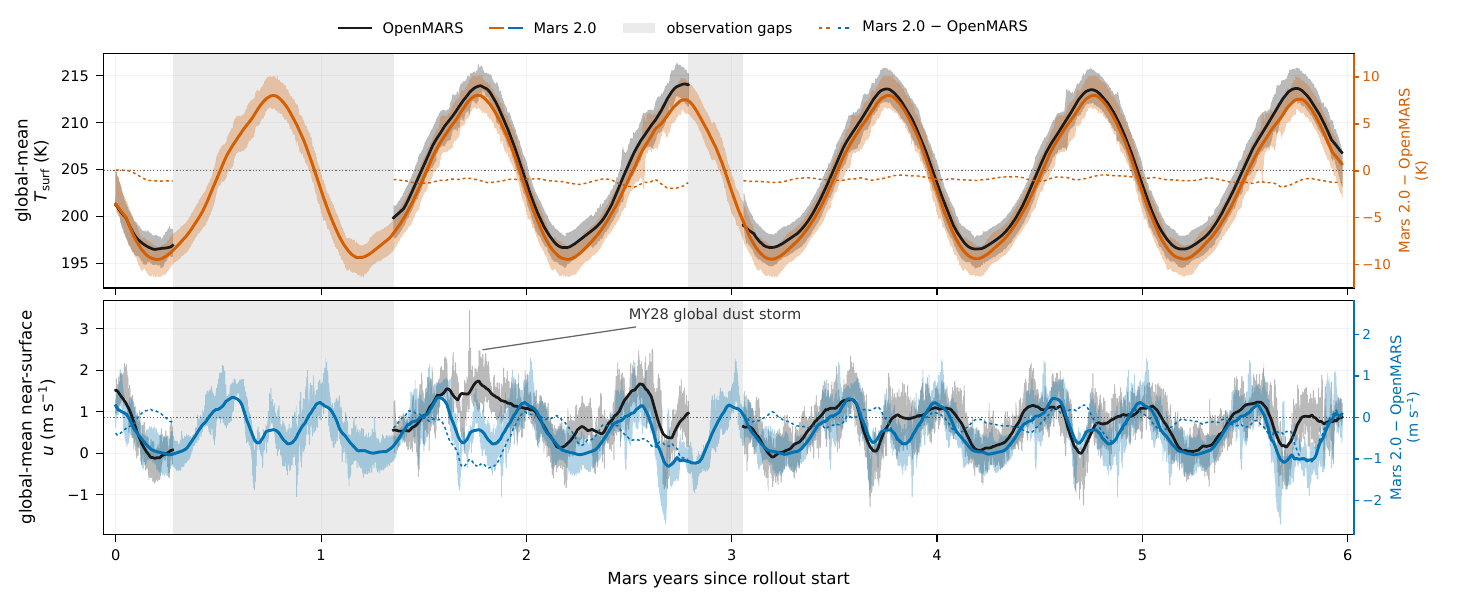}
  \caption{5.97 Mars years (MY27--32) of global-mean surface temperature and
  near-surface zonal wind for the model fine-tuned on 1.68 Mars years (orange for
  $T_{\mathrm{surf}}$, blue for $u$) against OpenMARS (black). Heavy lines are
  running means over a tenth of a Mars year, the raw series is faded, dashed lines show model error, and
  observation gaps are in gray. The rollout repeats the climatological seasonal cycle without drift,
  but it cannot reproduce dust-driven interannual variability, and misses the
  MY28 global dust storm.}
  \label{fig:bridge}
\end{figure}

Most rollouts from the model fine-tuned on 0.05 Mars years (0.26\% of the pretraining data) drift during the 720-sol gap and are terminated when observations resume. With 0.11 Mars years (0.53\%) or more of fine-tuning data, all model rollouts stay stable to the end of the 5.97-year test record, with one exception: the 0.21-year model, which develops a large training--validation loss gap indicating overfitting.
Once long-term stability is achieved, accuracy continues to improve with additional fine-tuning data. Validation error decreases and levels off beyond roughly 0.4 Mars years, with similar saturation on the held-out years. The annual $T_{\mathrm{surf}}$ amplitude increases from 0.36 of the OpenMARS value at 0.11 Mars years to 0.90 at 0.42. With 1.68 Mars years, the model reproduces the OpenMARS annual $T_{\mathrm{surf}}$ cycle to 1\% in amplitude and 0.4\dg{} in phase, while reducing the spectral distance from 0.71 without fine-tuning to 0.34 on a storm-free test segment.

The fine-tuned rollouts repeat an essentially identical climatological year. This is because their only interannually varying input is solar radiation, which barely
changes from one Mars year to the next. Interannual variability on
present-day Mars is dust-driven \citep{montabone2015eight}, and our model does not represent atmospheric dust. Therefore, the MY28 global dust storm is missed entirely (Figure~\ref{fig:bridge}), and the spectral distance increases from 0.33--0.36
in years without a global dust storm to 0.46--0.50 in the segment containing one. The largest
discrepancies in $u$ coincide with dusty periods (Figure~\ref{fig:bridge}),
while the $T_{\mathrm{surf}}$ error is a smaller, nearly constant bias that is
present in every year. The model also fills both gaps in a visually plausible way, and resumes close to the right level and along the same seasonal slope as the observations that follow.

\subsection{Training and inference performance}
Early-Mars training required $\sim$30 wall-hours on four 40-GB A100 GPUs, and fine-tuning required $\sim$1--4 hours. Mars 2.0 simulates one Martian year in 27 seconds on a single A100 GPU, compared with $\sim$8 hours on one AMD EPYC CPU core for the GCM, a $\sim$1070$\times$ wall-clock speedup.

\section{Conclusions and future work}
\label{sec:limitations}

Mars 2.0 performed well across all four test cases: in-domain, its error was comparable to that between separate GCM realizations; it remained stable with modestly higher error when interpolating or extrapolating obliquity; and, after fine-tuning on 8\% of the pretraining data, it reproduced the annual \(T_{\mathrm{surf}}\) cycle to 1\% in amplitude and 0.4\dg{} in phase across nearly six held-out years. These results show that Mars 2.0 is data-efficient, as it requires little fine-tuning data to adapt to a very different climate regime. Because the actual atmosphere of early Mars is unknown, our analysis is limited to assessing generalization across simulated climate states.
For present-day Mars, because dust is not included as an explicit input to Mars 2.0, the model has no direct representation of dust-storm forcing, limiting its ability to capture dust-driven interannual variability and individual global dust storms. However, prognostic dust-storm simulation is challenging even in physics-based
Mars GCMs, especially for the occurrence and evolution of global dust storms \citep{newman2015dust,bertrand2020gds,li2025dustdecay}. Our early-Mars simulations are dust-free, so this limitation does not affect them.
Future work includes emulating early Mars over a full obliquity cycle, roughly 120k Earth-years \citep{laskar2004long}, with continuously varying orbital forcing. We also plan to make Mars 2.0 probabilistic by using ensembles of forecasts to represent uncertainty. Generalization across different atmospheric compositions may be harder still,
because gases such as H$_2$ alter the radiative physics
\citep{ramirez2014warming,wordsworth2017transient,turbet2020measurements}. 
Extending the emulator to these conditions could help constrain the warming mechanisms that enabled transient liquid water on early Mars.

\begin{ack}
This research used resources of the National Energy Research Scientific Computing Center (NERSC), a Department of Energy User Facility using NERSC award ASCR-ERCAP0036719.
\end{ack}

\bibliographystyle{unsrtnat}
\bibliography{refs}

\newpage
\section*{NeurIPS Paper Checklist}

\begin{enumerate}

\item {\bf Claims}
    \item[] Question: Do the main claims made in the abstract and introduction accurately reflect the paper's contributions and scope?
    \item[] Answer: \answerYes{}
    \item[] Justification: The abstract and introduction state the four test cases and the scope of the study. The claims are limited to one early-Mars GCM configuration with obliquity varied across the tested cases and to transfer onto the OpenMARS present-day reanalysis.

\item {\bf Limitations}
    \item[] Question: Does the paper discuss the limitations of the work performed by the authors?
    \item[] Answer: \answerYes{}
    \item[] Justification: Section~5 states that the early-Mars evaluation is limited to simulated climate states because the actual early-Mars atmosphere is unknown, and that the present-day model cannot represent dust storms or dust-driven interannual variability.
    \item[] Guidelines:
    \begin{itemize}
        \item The answer \answerNA{} means that the paper has no limitation while the answer \answerNo{} means that the paper has limitations, but those are not discussed in the paper.
        \item The authors are encouraged to create a separate ``Limitations'' section in their paper.
        \item The paper should point out any strong assumptions and how robust the results are to violations of these assumptions (e.g., independence assumptions, noiseless settings, model well-specification, asymptotic approximations only holding locally). The authors should reflect on how these assumptions might be violated in practice and what the implications would be.
        \item The authors should reflect on the scope of the claims made, e.g., if the approach was only tested on a few datasets or with a few runs. In general, empirical results often depend on implicit assumptions, which should be articulated.
        \item The authors should reflect on the factors that influence the performance of the approach. For example, a facial recognition algorithm may perform poorly when image resolution is low or images are taken in low lighting. Or a speech-to-text system might not be used reliably to provide closed captions for online lectures because it fails to handle technical jargon.
        \item The authors should discuss the computational efficiency of the proposed algorithms and how they scale with dataset size.
        \item If applicable, the authors should discuss possible limitations of their approach to address problems of privacy and fairness.
        \item While the authors might fear that complete honesty about limitations might be used by reviewers as grounds for rejection, a worse outcome might be that reviewers discover limitations that aren't acknowledged in the paper. The authors should use their best judgment and recognize that individual actions in favor of transparency play an important role in developing norms that preserve the integrity of the community.
    \end{itemize}

\item {\bf Theory assumptions and proofs}
    \item[] Question: For each theoretical result, does the paper provide the full set of assumptions and a complete (and correct) proof?
    \item[] Answer: \answerNA{}
    \item[] Justification: The paper contains no theorems, lemmas, or formal theoretical results. Equation~(1) only defines the normalization used for selected evaluation metrics.

    \item {\bf Experimental result reproducibility}
    \item[] Question: Does the paper fully disclose all the information needed to reproduce the main experimental results of the paper to the extent that it affects the main claims and/or conclusions of the paper (regardless of whether the code and data are provided or not)?
    \item[] Answer: \answerYes{}
    \item[] Justification: Sections~2--3 specify the GCM configuration and data splits, model state and forcing variables, architecture, training schedule, rollout initialization, stability criterion, metric definitions, normalization using the perturbed GCM realization, and treatment of observation gaps in the present-day reanalysis.


\item {\bf Open access to data and code}
    \item[] Question: Does the paper provide open access to the data and code, with sufficient instructions to faithfully reproduce the main experimental results, as described in supplemental material?

    \item[] Answer: \answerNo{}
    \item[] Justification: OpenMARS and the relevant simulator, emulator and method sources are cited, but our training and evaluation code is not released with the submission.

\item {\bf Experimental setting/details}
    \item[] Question: Does the paper specify all the training and test details (e.g., data splits, hyperparameters, how they were chosen, type of optimizer) necessary to understand the results?
    \item[] Answer: \answerYes{}
    \item[] Justification: Section~2 reports the data splits, optimizer, learning-rate schedule, batch size, precision, loss weighting, multistep curriculum, checkpoint averaging, noise fine-tuning, and number of seeds. Sections~3--4 specify the rollout protocol, evaluation criteria, fine-tuning data budgets, and train/validation/test years.

\item {\bf Experiment statistical significance}
    \item[] Question: Does the paper report error bars suitably and correctly defined or other appropriate information about the statistical significance of the experiments?
    \item[] Answer: \answerNo{}
    \item[] Justification: The early-Mars results report ranges across three
training seeds and stability counts across rollout starts, but we do not
report formal confidence intervals or statistical significance tests for
all experiments.

\item {\bf Experiments compute resources}
    \item[] Question: For each experiment, does the paper provide sufficient information on the computer resources (type of compute workers, memory, time of execution) needed to reproduce the experiments?
    \item[] Answer: \answerNo{}
    \item[] Justification: Section~4 reports wall-clock training, fine-tuning, inference, and GCM runtimes together with the corresponding GPU or CPU hardware. It does not report peak memory usage or storage requirements or total compute used across the full project.

\item {\bf Code of ethics}
    \item[] Question: Does the research conducted in the paper conform, in every respect, with the NeurIPS Code of Ethics \url{https://neurips.cc/public/EthicsGuidelines}?
    \item[] Answer: \answerYes{}
    \item[] Justification: The work uses simulator output and planetary reanalysis data and involves no human subjects, personally identifiable information, or data collected from people.

\item {\bf Broader impacts}
    \item[] Question: Does the paper discuss both potential positive societal impacts and negative societal impacts of the work performed?

    \item[] Answer: \answerNA{}
    \item[] Justification: This is a planetary climate emulation study with no human-subject, personal-data, or deployment component, and we do not identify a material societal impact within the scope of the work.

\item {\bf Safeguards}
    \item[] Question: Does the paper describe safeguards that have been put in place for responsible release of data or models that have a high risk for misuse (e.g., pre-trained language models, image generators, or scraped datasets)?
    \item[] Answer: \answerNA{}
    \item[] Justification: The work does not introduce or release a high-risk model or dataset for which misuse safeguards are applicable.

\item {\bf Licenses for existing assets}
    \item[] Question: Are the creators or original owners of assets (e.g., code, data, models), used in the paper, properly credited and are the license and terms of use explicitly mentioned and properly respected?
    \item[] Answer: \answerYes{}
    \item[] Justification: The principal external research assets are credited
    at the point of use and used in accordance with their stated terms. The
    Generic Planetary Climate Model is distributed under CeCILL v2, the
    OpenMARS MY24--32 standard databases under CC BY-NC-ND 4.0, and the
    DLWP-HEALPix implementation in NVIDIA PhysicsNeMo under Apache-2.0.

\item {\bf New assets}
    \item[] Question: Are new assets introduced in the paper well documented and is the documentation provided alongside the assets?

    \item[] Answer: \answerNA{}
    \item[] Justification: No new assets are released with the submission.

\item {\bf Crowdsourcing and research with human subjects}
    \item[] Question: For crowdsourcing experiments and research with human subjects, does the paper include the full text of instructions given to participants and screenshots, if applicable, as well as details about compensation (if any)?
    \item[] Answer: \answerNA{}
    \item[] Justification: The paper involves no crowdsourcing or research with human subjects; the data are simulator output and planetary reanalysis.

\item {\bf Institutional review board (IRB) approvals or equivalent for research with human subjects}
    \item[] Question: Does the paper describe potential risks incurred by study participants, whether such risks were disclosed to the subjects, and whether Institutional Review Board (IRB) approvals (or an equivalent approval/review based on the requirements of your country or institution) were obtained?
    \item[] Answer: \answerNA{}
    \item[] Justification: The paper involves no human subjects, so IRB approval or an equivalent review is not applicable.

\item {\bf Declaration of LLM usage}
    \item[] Question: Does the paper describe the usage of LLMs if it is an important, original, or non-standard component of the core methods in this research? Note that if the LLM is used only for writing, editing, or formatting purposes and does \emph{not} impact the core methodology, scientific rigor, or originality of the research, declaration is not required.
    \item[] Answer: \answerNA{}
    \item[] Justification: No LLM or agent is an important, original, or non-standard component of the core method or evaluation.

\end{enumerate}

\end{document}